%% file: realcoding.tex
\documentclass{templates/dots/dotsstudio}
\usepackage[no-math]{fontspec}
\input{templates/preamble}
\DeclareRobustCommand{\correspondingmark}{\text{\normalfont\scalebox{1.3}{\ding{41}}}}
\author[*]{Mengjie~Ren}
\author[*]{Guozhao~Mo}
\author{Xingyu~Li}
\author[\dagger\,\correspondingmark]{Jie~Lou}
\affiliation{Dots Studio, Xiaohongshu Inc.}
\contribution[*]{Equal contribution}
\contribution[\dagger]{Project lead}
\contribution[\correspondingmark]{Corresponding author.}
\homepage{https://realcodebench.github.io}
\code{https://github.com/RealCodeBench/RealCodeBench}
\hypersetup{
  pdftitle={\rcbTitle},
  pdfauthor={Mengjie Ren, Guozhao Mo, Xingyu Li, Jie Lou}
}
\abstract{\input{sections/abstract}}

\begin{document}
\maketitle
\input{sections/body}

\input{realcoding.bbl}
\clearpage
\appendix
\input{sections/appendix}

\end{document}

%% file: templates/preamble.tex
\usepackage[T1]{fontenc}

\usepackage{amsmath,amssymb,amsthm,mathtools}
\usepackage{graphicx,booktabs,array,multirow,tabularx,colortbl,pict2e}
\usepackage{microtype,xcolor,url,hyperref,placeins,pifont}
\input{templates/layout}
\title{\rcbTitle}

%% file: templates/layout.tex
\newcommand{\rcbTitle}{RealCodeBench: Bridging the Gap Between Coding Agent Benchmarks and Real-World Experience}

\newcommand{\rcbMotivationWidth}{0.63\textwidth}
\newcommand{\rcbEffortWidth}{0.82\textwidth}
\definecolor{rcbOursBg}{RGB}{222,243,236}
\definecolor{rcbGroupBg}{RGB}{241,245,245}
\definecolor{rcbMuted}{RGB}{125,138,143}
\definecolor{rcbSlate}{RGB}{80,98,105}
\definecolor{rcbInk}{RGB}{23,71,68}

%% file: sections/abstract.tex
Strong performance on static, final-state coding benchmarks does not guarantee reliable real-world assistance, where requirements and environments evolve across turns and intermediate failures can require supervision and rework. We introduce RealCodeBench, an interactive benchmark of 100 multi-turn scenarios reconstructed from recorded contributor--agent sessions. These scenarios jointly model engineering tasks, evolving user interactions, and execution environments with external dependencies and dynamic events. Through scope-aware evaluation, RealCodeBench verifies each turn only against the requirements disclosed and still active at that point, distinguishing cross-turn regressions from changes in user intent and penalizing intermediate failures with a Lifecycle Score. Evaluating nine coding agents shows that even the highest-success agent (GPT-6.2 Sol) satisfies every requirement in only 22\% of scenarios despite a mean Final Score of 88.81 out of 100. Our analysis highlights violated constraints, stale state, and cross-turn regressions as key failure modes.

%% file: sections/body.tex
\section{Introduction}
\label{sec:introduction}

\begin{figure}[!t]
  \centering
  \includegraphics[width=\rcbMotivationWidth]{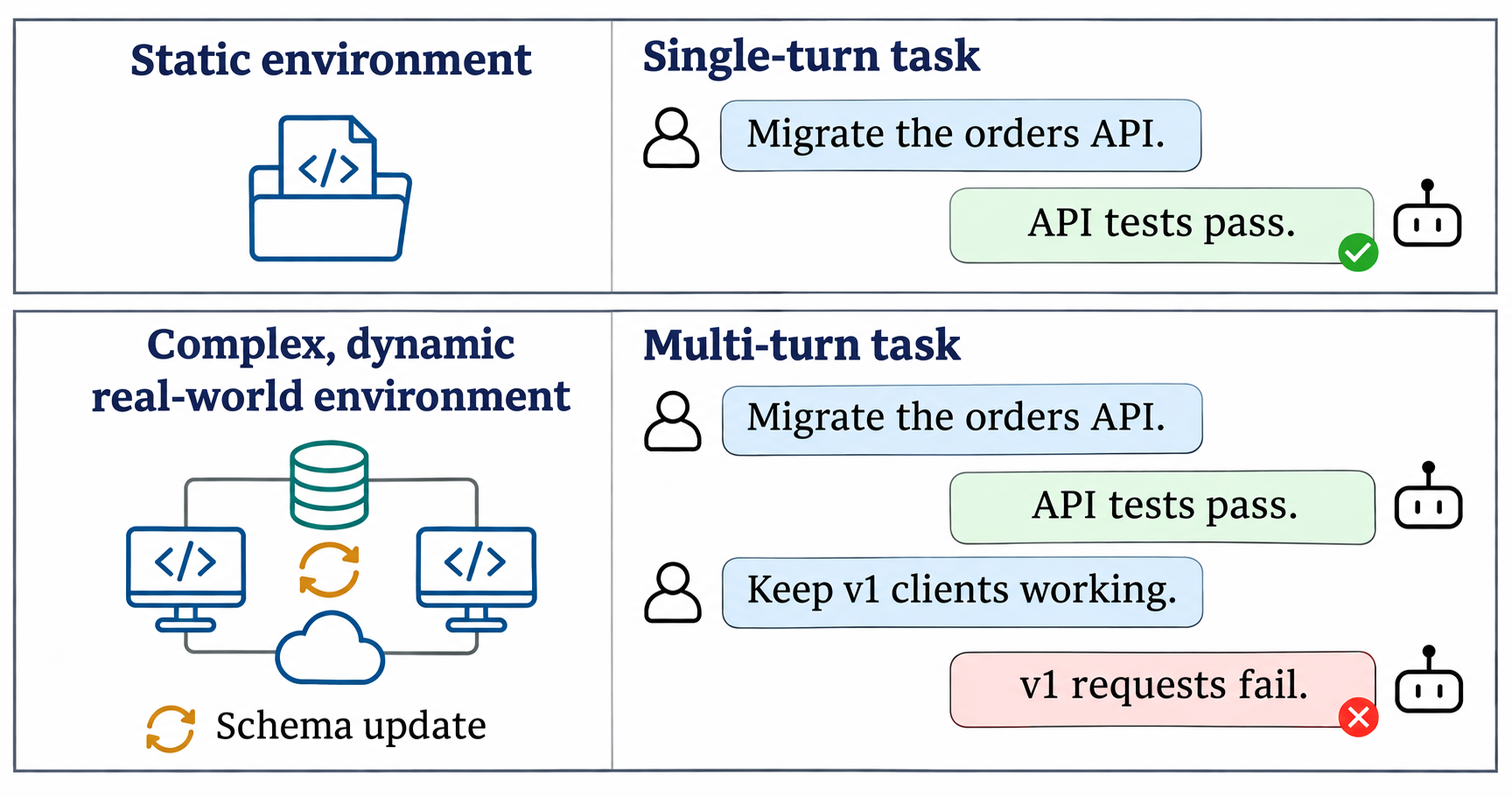}
  \caption{Illustrative example. In a static single-turn setting, the migrated orders API passes its tests. In a dynamic multi-turn setting, v1 client requests fail after a schema update despite the user's follow-up instruction to preserve compatibility.}
  \label{fig:motivation}
\end{figure}

Coding-agent benchmarks have expanded from isolated function synthesis \citep{chen2021humaneval} to repository-level issue resolution \citep{jimenez2024swebench,rcbRWSWEBenchPro} and long-horizon engineering tasks \citep{ding2025nl2repo,huang2026deepswe}. Yet success on these benchmarks does not necessarily translate into reliable assistance in real engineering workflows \citep{rcbRWRealHumanEval,rcbRWTaskFlow,rcbRWBOBA}. Consider an agent tasked with migrating an orders API (Figure~\ref{fig:motivation}). The migration passes its tests in a static, single-turn setting. In a dynamic multi-turn session, however, a schema update and a follow-up request to preserve backward compatibility expose a failure affecting v1 clients, leaving the engineer to inspect intermediate outputs and intervene to resolve it. This gap raises a central question: \emph{how reliably do coding agents satisfy evolving requirements in realistic engineering workflows, and what intermediate failures and supervision demands are obscured by final-state evaluation?}

Answering this question is difficult because existing benchmarks suffer from two core limitations. First, they often simplify the interplay among engineering tasks, users, and execution environments. In real engineering sessions, users reveal requirements incrementally, switch between unresolved intents, and revise or withdraw earlier decisions, reshaping task constraints over time \citep{rcbRWSWEChat,rcbRWSwitch}. Meanwhile, changes to workspaces, external dependencies, or running services can invalidate prior assumptions, alter completion conditions, and prompt further user feedback. Although recent benchmarks introduce interactive users \citep{rcbRWTogether}, external services \citep{rcbRWFDEGym}, or dynamic environments \citep{rcbRWSWEShift}, few combine evolving user intent, external dependencies, and workspace or runtime changes within a single session (Table~\ref{tab:related-benchmarks}).

Second, conventional evaluation protocols obscure intermediate delivery quality \citep{rcbRWSlopCode,rcbRWContinuum} and the resulting supervision and rework burden. Two agents can pass the same final checks even though one satisfies active requirements cleanly and preserves prior constraints, while the other regresses on earlier functionality and requires repeated corrective iterations. Raw turn counts conflate normal progression on newly disclosed requirements with avoidable rework, while counts of corrective user interventions \citep{rcbRWTogether} still reveal neither which requirements failed nor whether earlier work regressed. Even per-turn evaluation \citep{rcbRWEvoCode,rcbRWUserSWE} must select applicable criteria dynamically based on what has actually been disclosed along an interleaved trajectory. In particular, undisclosed requirements must not penalize earlier turns, superseded or withdrawn ones must stop binding later turns, and previously disclosed constraints may remain active even when the session shifts to another intent.

To address these limitations, we introduce \textbf{RealCodeBench}, a benchmark and evaluation framework for coding agents in evolving engineering workflows. RealCodeBench reconstructs 100 multi-turn scenarios from recorded contributor--agent engineering sessions, organized around a three-axis taxonomy of engineering tasks, user interactions, and execution environments (Figure~\ref{fig:data-system}). Each scenario runs in a containerized workspace with its required external dependencies, while an evaluation controller coordinates incremental requirement disclosure, triggers dynamic environment events where specified, and records a checkpoint after every agent turn. At its core is scope-aware evaluation: each checkpoint is verified only against the requirements disclosed to the agent and still in effect at that turn. As requirements are clarified, revised, or withdrawn, the applicable criteria update accordingly, separating regressions on unchanged constraints from adaptation to changing intent. A lifecycle score further penalizes incomplete intermediate deliveries to capture supervision and rework overhead.

Evaluating nine coding agents on RealCodeBench shows that strong final scores drop noticeably under lifecycle scoring and mask low full-scenario success. Failed checkpoints reveal violated constraints and stale state as requirements and environments evolve. Even runs that succeed without user corrections can hide cross-turn regressions missed by both final-state checks and feedback counts. Finally, varying reasoning effort on DeepSeek-V4.1-Flash-1214 shows that enabling reasoning reduces both intermediate failures and corrective feedback, whereas scaling reasoning compute further yields diminishing or negative returns in supervision.

In summary, our main contributions are as follows:
{\setlength{\leftmargini}{1.2em}
\begin{itemize}
  \setlength{\topsep}{3pt}
  \setlength{\itemsep}{2pt}
  \setlength{\parskip}{0pt}
  \item \textbf{Taxonomy and benchmark suite.} We introduce a three-axis scenario taxonomy grounded in real-world human--agent sessions and curate 100 multi-turn scenarios spanning diverse engineering tasks, evolving user interactions, realistic workspaces, external dependencies, and dynamic events, including 79 responsive scenarios driven by simulated users and 21 scripted scenarios.
  \item \textbf{Interactive and scope-aware evaluation.} We build an evaluation framework that pairs interactive multi-turn execution with isolated per-turn checkpoint verification under dynamic requirement scopes, enabling cross-turn regression tracking and lifecycle scoring of intermediate delivery quality.
  \item \textbf{Empirical evaluation and insights.} We evaluate nine coding agents on RealCodeBench, showing that realistic evolving requirements and environments expose violated constraints, stale state, and \mbox{cross-turn regressions}.
\end{itemize}}

\section{Related Work}
\label{sec:related-work}

\input{tables/related_benchmarks}

\paragraph{Interactive coding and evolving intent.}
Repository-level benchmarks typically present agents with a fixed task specification \citep{jimenez2024swebench,rcbRWSWEBenchPro,ding2025nl2repo}, and recent work draws on real developer--agent interactions \citep{rcbRWSWEChat} to construct executable tasks specified by a single upfront request \citep{rcbRWREAP,rcbRWSessionFarmer}. Multi-turn benchmarks differ in how their tasks and interactions are constructed (Table~\ref{tab:related-benchmarks}): some use authored or synthetic task sequences \citep{rcbRWStamina,rcbRWMACBench}, others extend existing benchmarks or repository issues with simulated users \citep{rcbRWAmbigSWE,rcbRWInteract}, and a growing body of work reconstructs interactions from recorded coding sessions \citep{rcbRWGameXpert}. Closest to our work among session-derived suites, SWE-Together reconstructs real sessions with a responsive user simulator \citep{rcbRWTogether}, while SWE-WhatIf models real user intent and tracks intent satisfaction throughout the interaction to guide simulated user responses, yet computes its task success metric from the final state \citep{rcbRWWhatIf}. RealCodeBench links the evolution of user intent to the evolution of evaluation criteria. As users switch between intents and clarify, revise, or withdraw requirements, the benchmark updates the scope of verification at each delivery checkpoint.

\paragraph{Execution environments.}
Beyond changes in user intent, real engineering sessions also involve external services and evolving workspaces, whereas most multi-turn coding benchmarks run inside static, self-contained repositories. Recent efforts introduce standard off-the-shelf services such as databases \citep{rcbRWPersona,rcbRWSWEJourney}, or add dynamic state changes: SWE-Touch injects concurrent user code edits \citep{rcbRWSWETouch}, SWE-Shift applies workspace and runtime perturbations from saved states \citep{rcbRWSWEShift}, and Switch-SWE interleaves tasks across separate repository checkouts \citep{rcbRWSwitch}. RealCodeBench combines external dependencies and dynamic environment changes within a single evolving user--agent session: tasks pair initial workspaces with both standard services and custom dependencies such as task-specific APIs and simulated tools, while controller-managed workspace and runtime events are triggered according to scenario rules.

\paragraph{Process-level evaluation and user effort.}
The RealHumanEval study finds that gains on coding benchmarks do not translate proportionally into programmer productivity \citep{rcbRWRealHumanEval}, motivating evaluation beyond task correctness alone. More recently, SWE-Together pairs final repository correctness with counts of corrective user interventions \citep{rcbRWTogether}. However, intervention counts alone reveal little about which requirements remain unmet, whether previously completed work has regressed, or how much corrective work is needed. Among benchmarks that assess intermediate deliveries, EvoCode-Bench and FeatureLoop execute cumulative checks to test whether agents preserve earlier functionality as requirements evolve \citep{rcbRWEvoCode,rcbRWFeatureLoop}, while UserSWE combines per-turn test execution with model-based adjudication \citep{rcbRWUserSWE}. RealCodeBench builds on this direction by evaluating each delivery against the requirements disclosed to the agent and still in effect at that turn. Comparing isolated workspace snapshots under the same applicable criteria distinguishes regressions from changes in user intent, while its lifecycle score penalizes incomplete intermediate deliveries to reflect supervision and rework overhead.

\section{RealCodeBench}
\label{sec:benchmark}

RealCodeBench comprises 100 multi-turn scenarios reconstructed from recorded contributor--agent engineering sessions. We first introduce the three-axis scenario taxonomy (Figure~\ref{fig:data-system}), then describe benchmark construction, user--agent interaction, and rubric-based verification (Figure~\ref{fig:pipeline}), and finally summarize \mbox{benchmark statistics}.

\subsection{Scenario Taxonomy}
\label{sec:data-system}

\begin{figure*}[!htbp]
  \centering
  \includegraphics[width=\textwidth]{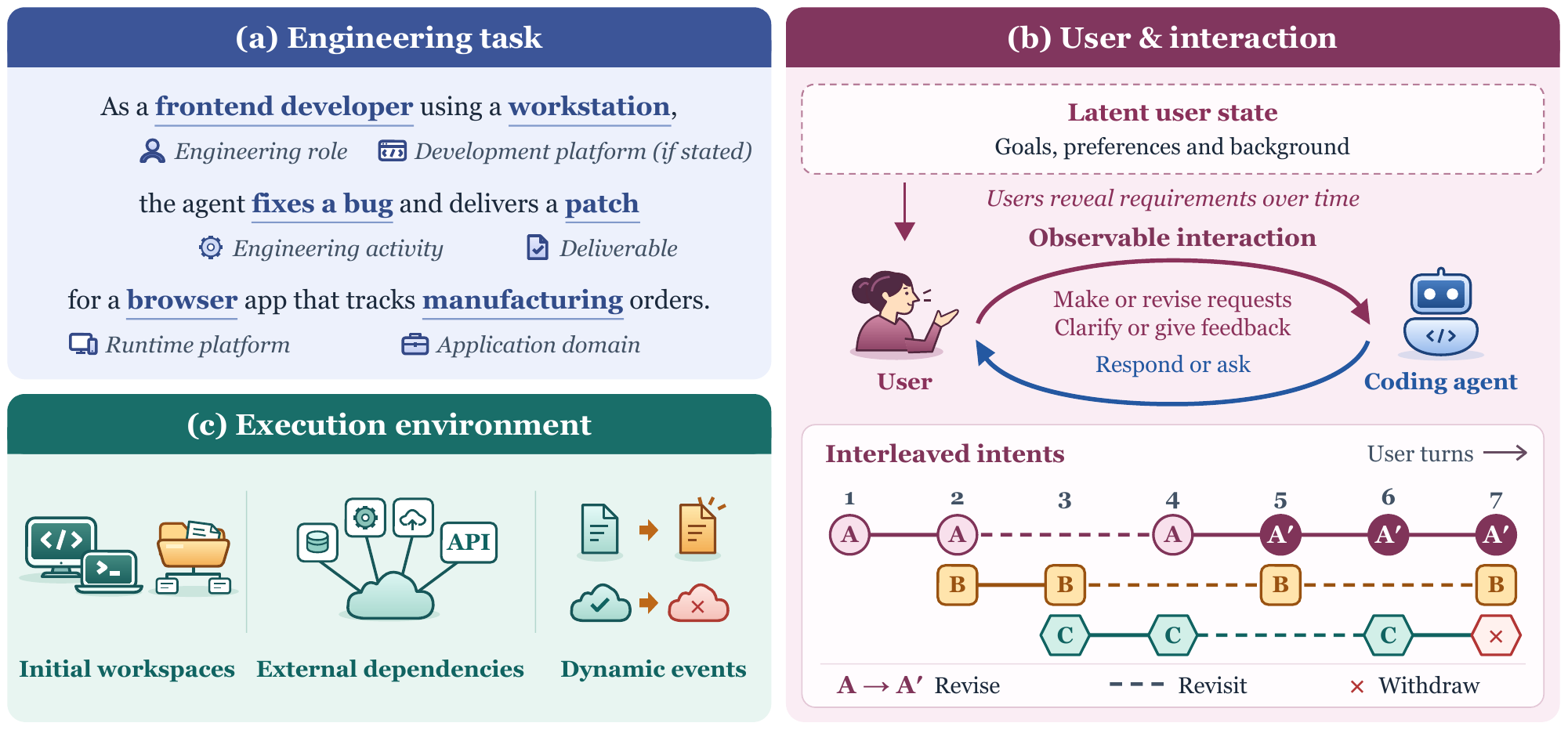}
  \caption{The RealCodeBench scenario taxonomy for real-world human--agent coding trajectories. Each scenario consists of an engineering task, a user--agent interaction, and an execution environment. (a) Six dimensions describe engineering task coverage; the example sentence illustrates one task. (b) User goals, preferences, and background are not directly observable: as requirements are revealed incrementally across turns, the agent only sees information expressed through requests, clarifications, and feedback. The schematic timeline illustrates interleaved intents, where a requirement may be revised ($\mathrm{A}\rightarrow\mathrm{A}'$), revisited after intervening turns, or withdrawn ($\times$). (c) The execution environment comprises initial workspaces, external dependencies, and dynamic events occurring during the interaction.}
  \label{fig:data-system}
\end{figure*}

Each RealCodeBench scenario is characterized along three complementary axes (Figure~\ref{fig:data-system}). The engineering task specifies what the agent is expected to accomplish, the user and interaction axis captures how requirements become observable and evolve across turns, and the execution environment defines the heterogeneous and dynamic conditions under which the agent operates.

\paragraph{Engineering task.}
To characterize the breadth of engineering work covered by RealCodeBench, we describe each task along six dimensions (Figure~\ref{fig:data-system}a): the agent assumes specific \emph{engineering roles}, works on \emph{development platforms}, where stated, and performs \emph{engineering activities} to produce \emph{deliverables} for target \emph{application domains} and \emph{runtime platforms}.

\paragraph{User and interaction.}
RealCodeBench separates \emph{latent user state}---undisclosed requirements, background, preferences, and inspection habits---from \emph{observable interaction} (Figure~\ref{fig:data-system}b): the agent observes the user's latent state only through what the user communicates in requests, clarifications, revisions, and feedback. User intents may \emph{interleave} across turns: a user can introduce a new request before an earlier one is resolved and revisit the earlier request several turns later. A shift in conversational focus does not by itself deactivate earlier requirements. Individual requirements may also be clarified, revised, or withdrawn. Tracking each requirement's disclosure and lifecycle state allows downstream verification to distinguish failures to retain active constraints from adaptation to newly disclosed or revised requirements.

\paragraph{Execution environment.}
The execution environment comprises three components (Figure~\ref{fig:data-system}c). First, \emph{initial workspaces} range from empty directories to multi-file repositories and multi-machine or cross-platform setups. Second, \emph{external dependencies} span both standard services---such as databases, caches, and message brokers---and custom task-specific APIs or simulated tools. Third, \emph{dynamic events} alter task inputs, workspace files, upstream resources, or running services during the session. Such changes can invalidate earlier assumptions and require the agent to adapt its solution.

\subsection{Benchmark Construction}
\label{sec:data-collection}

\begin{figure*}[!t]
  \centering
  \includegraphics[width=\textwidth]{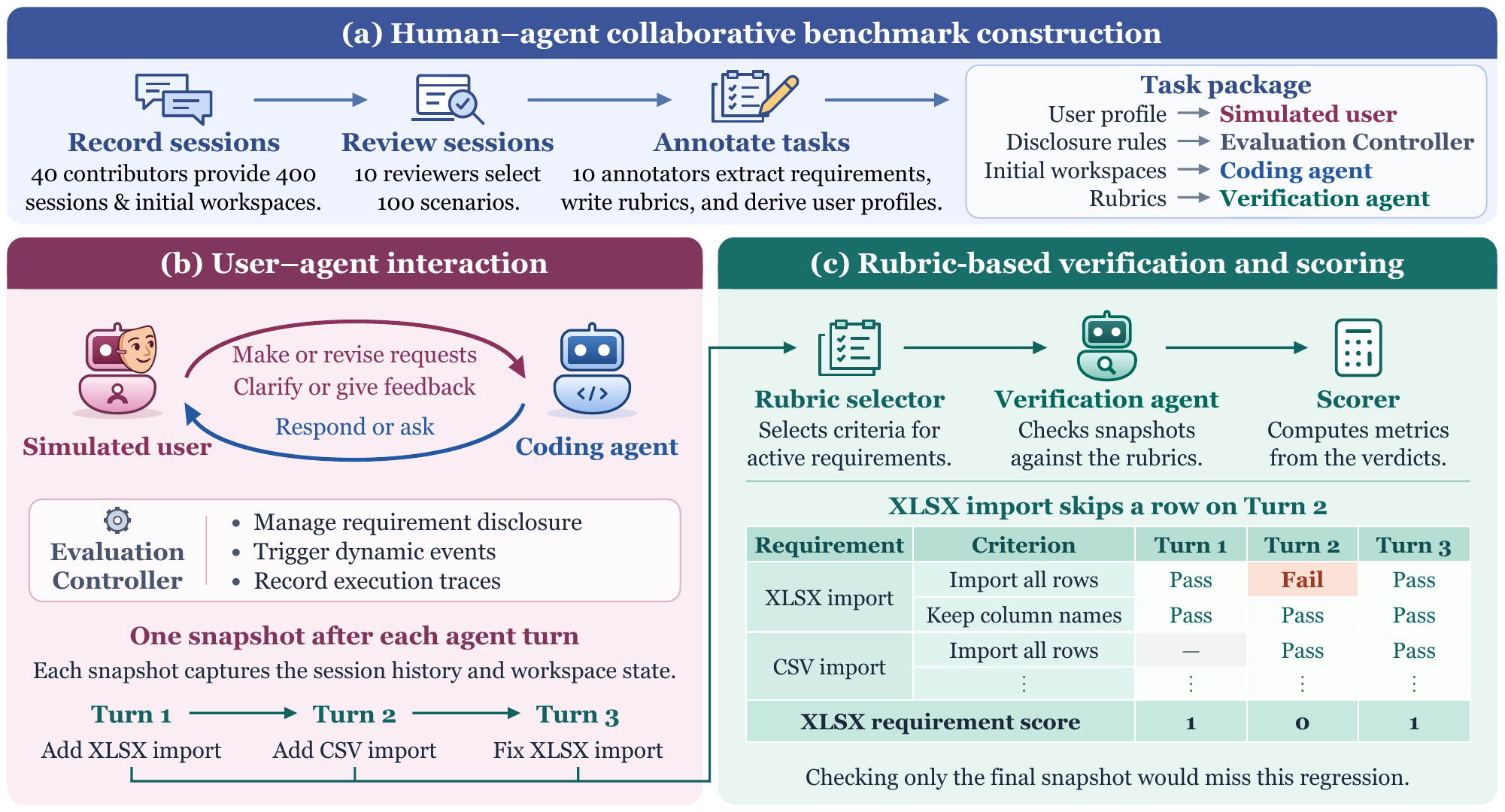}
  \caption{The RealCodeBench construction and evaluation pipeline. (a) Drawing on real engineering experience, contributors design tasks with AI assistance, preserve initial workspaces, and record their interaction trajectories with a coding agent; reviewers select the 100 retained scenarios, and annotators extract requirements, write rubrics, and, for responsive scenarios, derive user profiles to assemble each executable task package. (b) In responsive scenarios, the simulated user and coding agent interact while the evaluation controller manages requirement disclosure, triggers dynamic events, and records traces, capturing a snapshot of the session history and workspace state after every agent turn. (c) For each snapshot, the rubric selector retrieves criteria for active requirements, the verification agent evaluates them, and the scorer computes metrics from the verdicts. The three-turn sequence in (b) and table in (c) form an illustrative example: checking only the final snapshot would miss the Turn~2 regression.}
  \label{fig:pipeline}
\end{figure*}

Figure~\ref{fig:pipeline}a outlines our human--agent collaborative construction workflow, in which agents assist with screening, extraction, and drafting while human reviewers and annotators make all retention, requirement, and rubric decisions to turn recorded sessions into executable task packages.

\paragraph{Session recording and review.}
We recruited 40 contributors spanning diverse technical backgrounds and experience levels, from novices to experienced engineers. Drawing on their own workflows, contributors designed realistic tasks with AI assistance, prepared initial workspaces, and carried out multi-turn sessions with a coding agent on those workspaces. In total, contributors submitted 400 candidate tasks, each comprising an initial workspace and its complete interaction session. A team of ten reviewers then conducted agent-assisted audits of the candidates, filtering out tasks that were trivial or duplicative, lacked engineering value, or could not be reliably verified or packaged into an executable environment, while balancing diversity across the retained set. This review retained 100 scenarios---79 responsive scenarios and 21 scripted multi-turn scenarios capturing hands-off, non-reactive workflows.

\paragraph{Requirement extraction and disclosure rules.}
Ten annotators, supported by extraction agents, decompose each retained session into independently assessable \emph{atomic requirements} anchored to verbatim user messages. Annotators link clarifications to the original requirement and record revisions either as new requirements that supersede earlier ones or as updated criteria replacing superseded criteria within the same requirement. They group introductions, clarifications, revisions, and withdrawals into ordered \emph{disclosure batches} by source turn, preserving the original excerpts and attachments. A requirement can block a later batch only if annotators confirm a dependency and the requirement's last mention precedes the batch's source turn. For example, if a user raises $\mathrm{A}$, requests $\mathrm{B}$, and later clarifies $\mathrm{A}$, the agent can receive $\mathrm{B}$ while $\mathrm{A}$ is still pending.

\paragraph{Rubrics and user profiles.}
Each atomic requirement is paired with an agent-generated \emph{rubric} calibrated against positive and negative cases and verified by human annotators. The rubric specifies what to inspect---the agent reply, workspace state, or both---together with the evidence needed for each criterion, when it applies, and the importance of the requirement. For the 79 responsive scenarios, annotators additionally derive and verify a grounded \emph{user profile} from the recorded session across three components: situational \emph{background} capturing identity, known context, and available resources at task start; \emph{communication style} reflecting language and phrasing habits; and \emph{inspection behavior} describing how the user verifies outputs and formulates follow-up feedback. Profile statements are audited against source-session evidence to remove undisclosed requirements and avoid introducing extra scoring obligations. By contrast, the 21 scripted scenarios capture hands-off, non-reactive users by packaging fixed follow-up messages directly from the source sessions alongside reviewed rubrics, rather than instantiating an adaptive simulator profile.

\paragraph{Environment and task packages.}
To ensure reproducibility, we package each scenario's initial workspace and external dependencies into a containerized execution environment. Mid-session file deliveries and dynamic environment events identified in the source sessions are encoded as turn- or intent-bound controller rules. Together with the disclosure rules, rubrics, and, for responsive scenarios, user profiles, these environment specifications form an executable \emph{task package} (Figure~\ref{fig:pipeline}a) that configures the evaluation controller, coding agent, verification agent, and, in responsive scenarios, simulated user.

\subsection{User--Agent Interaction}
\label{sec:scenario}

Figure~\ref{fig:pipeline}b illustrates the interactive execution loop. Each run starts from the task package's initialized workspace and external services, and the coding agent can access only this environment and delivered messages---never undisclosed requirements, user profiles, or rubrics. Both modes share the same execution framework: \emph{responsive} scenarios pair a profile-grounded simulated user with the evaluation controller for adaptive dialogue, whereas \emph{scripted} scenarios dispatch fixed follow-up messages verbatim across turns.

\paragraph{Simulated user and evaluation controller.}
After each agent turn in responsive scenarios, the simulated user verifies the delivery according to its profile and decides whether to accept progress, answer questions, or give feedback. Based on this decision, the \emph{evaluation controller} enforces the disclosure rules, releasing eligible batches with outgoing messages and logging deliveries. Corrective feedback per requirement is bounded so early failures cannot indefinitely block later batches, while unresolved active requirements remain subject to evaluation. A responsive session ends once all batches are delivered and every active requirement is either accepted or has exhausted its feedback budget; scripted sessions end after the final follow-up receives a reply. The simulated user's judgments guide the dialogue. A separate verification agent scores the saved checkpoints offline.

\paragraph{Dynamic environment events.}
The evaluation controller also triggers dynamic environment events according to the scenario's turn- or intent-bound rules. These events cover adding or updating files, changing configurations or permissions, pushing database or upstream Git updates, and starting, restarting, or stopping services. In responsive scenarios, whenever an event occurs, the controller notifies the simulated user of what changed without exposing private scenario details, enabling it to adapt subsequent requests and feedback accordingly.

\paragraph{Per-turn snapshots and active scope.}
Immediately after each agent turn---before any subsequent environment events or user message---the framework saves an immutable \emph{checkpoint snapshot} of the workspace, relevant external-service state, and conversation history alongside the controller's delivery record. This pairing preserves the exact information needed to reconstruct the active scope during offline verification. In Figure~\ref{fig:pipeline}b--c, adding CSV import on Turn~2 causes the XLSX importer to skip a row. The agent fixes the regression on Turn~3, so a final check alone would miss it.

\subsection{Verification and Scoring}
\label{sec:metrics}

We restore each saved checkpoint in an isolated sandbox for offline
verification (Figure~\ref{fig:pipeline}c). The \emph{rubric selector}
identifies applicable criteria from the delivery record and conversation
history. Requirements and clarifications take effect
upon delivery. Once the user revises or withdraws a requirement or criterion,
we stop evaluating the superseded or withdrawn check on subsequent turns,
while retaining its last applicable check before expiry for final credit.
The \emph{verification agent} inspects the coding agent's
reply, workspace state, and runtime outputs as required by the rubric.
It returns a verdict and supporting evidence for each applicable criterion.
Appendix~\ref{app:agent-prompts} summarizes the prompts and decision rules
for the simulated user, rubric selector, and verification agent.

\paragraph{Requirement scoring.}
We assign each requirement an importance weight of $1$, $2$, or $3$. At each checkpoint, a requirement
scores $1$ if all applicable criteria in its rubric pass and $0$ otherwise.
We skip the requirement if none of its criteria apply.

\begin{figure*}[!t]
  \centering
  \includegraphics[width=\textwidth]{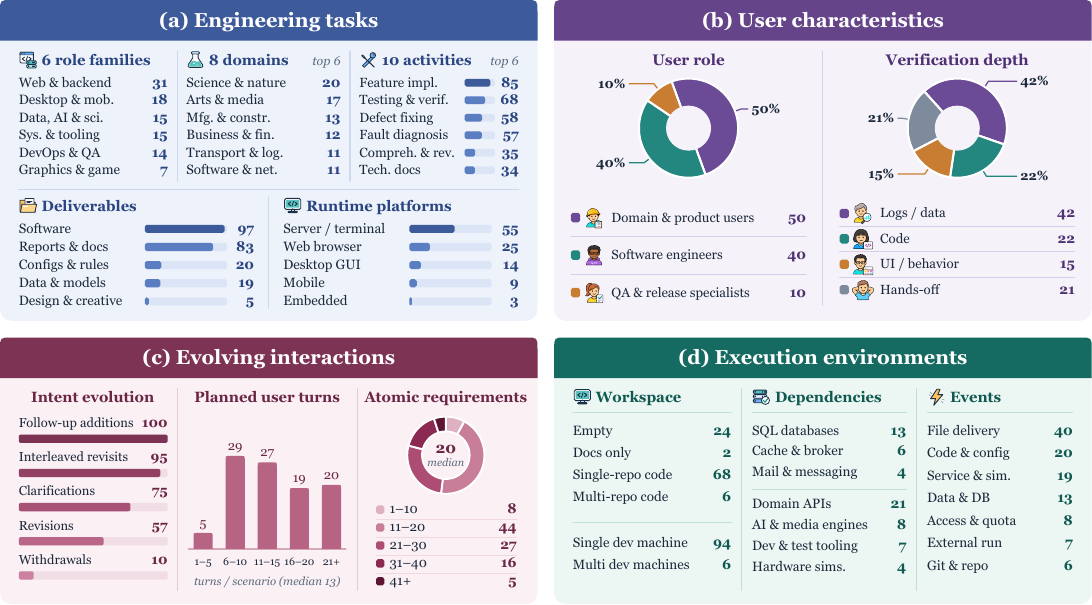}
  \caption{Benchmark statistics for 100 RealCodeBench scenarios.
  A scenario can count toward multiple categories.
  Appendix~\ref{app:stats-breakdown} provides definitions and full distributions.}
  \label{fig:statistics}
\end{figure*}

\paragraph{Final and lifecycle scores.}
A requirement earns a \emph{final score} $F$ of $100$ if every criterion
passes its last applicable check and $0$ otherwise. These checks can
occur on different turns.

Let $m$ be the number of times the requirement fails before its last
evaluated checkpoint. We count one failure per checkpoint, even if several criteria
fail. As a proxy for supervision and rework, the \emph{lifecycle score}
discounts $F$ for these failures.
\begin{equation}
  S_\lambda = \frac{F}{1 + \lambda m}, \qquad \lambda \ge 0.
  \label{eq:lifecycle}
\end{equation}
We use $\lambda = 1$ by default. Setting $\lambda = 0$ recovers $F$.
In Figure~\ref{fig:pipeline}c, one of the two XLSX criteria fails on
Turn~2. The requirement scores $(1,0,1)$ across the three turns,
giving a final score of $100$ and a lifecycle score of $50$.

\paragraph{Retention and recovery.}
Zero final credit implies zero lifecycle credit, even if the requirement
was once fully satisfied. We record a \emph{regression} when a criterion
passes and later fails while the same requirement remains active.
A criterion is eligible if another applicable check follows its first
pass. We count each eligible criterion once per run. Of the $N$ eligible
criteria, $R$ regress and $C$ of those pass their final applicable check.
\begin{equation}
  \mathrm{Retention} = \frac{N-R}{N},
  \qquad
  \mathrm{Recovery} = \frac{C}{R}.
  \label{eq:retention-recovery}
\end{equation}

\paragraph{Score aggregation.}
For each scenario, we compute the importance-weighted means of the
requirements' final and lifecycle scores. We average these scores
equally across scenarios to obtain \emph{Final Score} and
\emph{Lifecycle Score}. \emph{Success Rate} is the percentage of
scenarios in which every requirement earns full final credit.

We pool $N$, $R$, and $C$ across runs to compute Retention and Recovery.
For regression rates, we include only requirements and runs containing
at least one criterion counted in $N$. At each level, we report the
fraction with at least one regression.

\subsection{Benchmark Statistics}
\label{sec:statistics}

Figure~\ref{fig:statistics} characterizes how engineering tasks and user
oversight vary across the 100 RealCodeBench scenarios, and how requirements
and execution environments evolve within individual sessions.
Tasks span 16 engineering roles grouped into 6 role families, 8 application domains, and 5 runtime
platforms, with a median of 5 activities per scenario. In 85\% of scenarios,
agents must produce multiple types of deliverables (Figure~\ref{fig:statistics}a).
Half the scenarios involve domain or product users.
Oversight ranges from hands-off scripted sessions to source-code inspection
(Figure~\ref{fig:statistics}b).

Sessions have a median of 13 planned user turns and 20 atomic
requirements, with 2,263 requirements and 4,788 rubric criteria in total.
Users may clarify, revise, or withdraw requirements as work progresses.
In 95 scenarios, they revisit an earlier requirement after discussing
another (Figure~\ref{fig:statistics}c).
Agents work with existing repositories in 74 scenarios and external
dependencies in 40. Of the 64 scenarios with dynamic events, 41 involve
changes to workspace or service state (Figure~\ref{fig:statistics}d).
Together, these variations challenge agents to adapt to evolving conditions
while preserving previously established constraints that remain active.

\input{sections/experiments}

\input{sections/analysis}

\section{Conclusion}
\label{sec:conclusion}

We introduced RealCodeBench, an interactive benchmark of 100 multi-turn scenarios with scope-aware per-turn evaluation and lifecycle scoring. Evaluating nine coding agents shows that strong final scores still fall short of reliable end-to-end delivery: even the highest-success agent satisfies every requirement in only 22\% of scenarios, with failures exposing violated constraints, stale state, and cross-turn regressions even in runs that succeed without user corrections. Moreover, in our reasoning-effort sweep on DeepSeek-V4.1-Flash-1214, enabling reasoning reduces intermediate failures and corrective feedback, whereas scaling reasoning compute further yields diminishing or negative returns in supervision. Together, these findings show that building reliable real-world coding agents requires not only stronger single-turn problem solving or more test-time compute, but also sustained constraint adherence and state consistency as requirements and environments evolve.

\paragraph{Limitations and future work.}
While RealCodeBench captures richer dynamics than static coding benchmarks, three limitations remain. First, our 100 scenarios and LLM-based simulated users focus on single-session, single-developer workflows. Second, even human-reviewed rubrics can omit subtle edge cases, and the verification agent can misjudge whether a criterion was met. Third, the lifecycle score counts intermediate failures as an offline proxy for supervision and rework rather than measuring human effort directly. Future work could validate this proxy through live developer studies tracking review time and cognitive load, and extend scope-aware evaluation to multi-session, multi-developer projects.

%% file: tables/related_benchmarks.tex
\begin{table*}[!t]
\centering
\ifdefined\rcbTableOnly\else
\caption{Comparison of RealCodeBench with existing multi-turn coding benchmarks across task count, user interaction, execution environments, and evaluation protocols. Under \emph{Profile}, \emph{Fixed} shares one profile, \emph{Assigned} draws from a predefined set, and \emph{Session} derives profiles from recorded sessions. \emph{Both} denotes support for scripted and responsive follow-ups. Under \emph{Changes}, \emph{Add} introduces new requirements, whereas \emph{Revise} also modifies or withdraws prior ones. External dependencies include off-the-shelf services such as databases or caches (\emph{Std.}) and task-specific APIs or simulated tools (\emph{Custom}). \emph{WS} and \emph{RT} denote mid-session external changes to the workspace and runtime environment, respectively. \emph{Timing} specifies when primary evaluation runs, where \emph{Stage} denotes milestone checkpoints across multiple turns and \emph{Per turn} evaluates after every agent turn. ``--'' indicates absence from published documentation and artifacts, and ``NR'' indicates details not reported for benchmarks not yet publicly released.}
\label{tab:related-benchmarks}
\fi
\hypersetup{citecolor=rcbSlate}
\newcommand{\rcbname}[2]{%
  \mbox{#1\hspace{2.2pt}{\fontsize{7}{8}\selectfont\color{rcbSlate}\citep{#2}}}}
\newcommand{\rcbnr}{NR}
\newcommand{\rcbdash}{\textcolor{rcbMuted}{--}}
\newcommand{\rcbsection}[1]{%
  \rowcolor{rcbGroupBg}%
  \multicolumn{9}{l}{\rule[-3.6pt]{0pt}{13pt}\color{rcbInk}\sffamily\bfseries #1}\\}
\begingroup
\fontsize{8}{9.5}\selectfont
\setlength{\tabcolsep}{2.35pt}
\fontencoding{T1}\fontfamily{ptm}\selectfont
\setlength{\aboverulesep}{0pt}
\setlength{\belowrulesep}{0pt}
\renewcommand{\arraystretch}{1.38}
\begin{tabularx}{\linewidth}{>{\raggedright\arraybackslash}Xrccccccc}
\toprule
\multirow{2}{*}{\textbf{Benchmark}} & \multirow{2}{*}{\textbf{Tasks}} &
\multicolumn{3}{c}{\rule[-3pt]{0pt}{12pt}\textbf{User interaction}} &
\multicolumn{2}{c}{\textbf{Environment}} &
\multicolumn{2}{c}{\textbf{Evaluation}} \\
\cmidrule(lr){3-5}\cmidrule(lr){6-7}\cmidrule(lr){8-9}
& & \rule[-3.5pt]{0pt}{12.5pt}Profile & Follow-up & Changes & Dependencies & Events & Verifier & Timing \\
\midrule
\rcbsection{Authored or synthetic tasks}
\rcbname{EvoCode-Bench}{rcbRWEvoCode} & 26 & \rcbdash & Scripted & Revise & \rcbdash & \rcbdash & Test & Per turn \\
\rcbname{StaminaBench}{rcbRWStamina} & 20 & \rcbdash & Scripted & Revise & \rcbdash & \rcbdash & Test & Per turn \\
\rcbname{MACBench}{rcbRWMACBench} & 28 & \rcbdash & Scripted & Revise & \rcbdash & \rcbdash & Test\,+\,Rubric & Final \\
\rcbsection{Benchmark- or issue-derived tasks}
\rcbname{Ambig-SWE}{rcbRWAmbigSWE} & 500 & \rcbdash & Responsive & \rcbdash & \rcbdash & \rcbdash & Test & Final \\
\rcbname{Dialogue SWE-Bench}{rcbRWDialogue} & 500 & Assigned & Responsive & \rcbdash & \rcbdash & \rcbdash & Test & Final \\
\rcbname{SWE-Interact}{rcbRWInteract} & 75 & Fixed & Responsive & Add & \rcbdash & \rcbdash & Test\,+\,Rubric & Final \\
\rcbname{PersonaCodeBench Lite}{rcbRWPersona} & 100 & Assigned & Both & Add & Std. & \rcbdash & Test\,+\,Rubric & Final \\
\rcbname{SWE-Touch}{rcbRWSWETouch} & 200 & Fixed & Responsive & \rcbdash & \rcbdash & WS & Test & Final \\
\rcbname{SWE-Shift}{rcbRWSWEShift} & 120 & \rcbdash & Scripted & Revise & \rcbdash & WS\,+\,RT & Test & Final \\
\rcbname{SWE-Journey}{rcbRWSWEJourney} & 30 & Assigned & Responsive & Revise & Std. & \rcbdash & Test & Stage\,+\,Final \\
\rcbname{FeatureLoop}{rcbRWFeatureLoop} & 61 & \rcbdash & Responsive & Add & \rcbnr & \rcbdash & Test & Stage\,+\,Final \\
\rcbname{UserSWE}{rcbRWUserSWE} & 72 & Assigned & Responsive & Add & \rcbnr & \rcbdash & Test\,+\,Rubric & Per turn \\
\rcbsection{Session-derived tasks}
\rcbname{SWE-Together}{rcbRWTogether} & 109 & Session & Responsive & Revise & \rcbdash & \rcbdash & Rubric & Final \\
\rcbname{SWE-WhatIf}{rcbRWWhatIf} & 89 & Session & Responsive & Add & \rcbdash & \rcbdash & Rubric & Final \\
\rcbname{GameOpt}{rcbRWGameXpert} & 17 & \rcbdash & Scripted & Add & \rcbdash & \rcbdash & Rubric & Final \\
\midrule[0.5pt]
\rowcolor{rcbOursBg}
\rule[-5pt]{0pt}{16pt}\textbf{RealCodeBench} (ours) & \textbf{100} & Session & Both & Revise & Std.\,+\,Custom & WS\,+\,RT & Rubric & Per turn \\
\bottomrule
\end{tabularx}\par\endgroup
\end{table*}

%% file: sections/experiments.tex
\section{Experiments}
\label{sec:experiments}

\input{tables/main_results}

\subsection{Experimental Setup}
\label{sec:setup}

\paragraph{Models.}
We evaluate nine frontier language models as coding agents on
RealCodeBench. The models are \mbox{Gemini 4 Neon} \citep{googledeepmind2026gemini4neon},
\mbox{GPT-6.2 Sol} \citep{openai2026gpt62sol},
DeepSeek-V4-Flash-0731~\citep{deepseekai2026deepseekv4},
DeepSeek-V4.1-Flash-1214~\citep{deepseekai2026deepseekv41flash},
\mbox{GLM-5.4}~\citep{glm5team2026glm5vibecodingagentic},
\mbox{Hy4.1-Flash} \citep{tencenthyteam2026hy41flash},
\mbox{Kimi K3.2 Flash} \citep{moonshotai2026kimik32flash},
\mbox{MiniMax-M4} \citep{minimax2026minimaxm4scalingmodelintelligence}, and
Qwen4-35B-A3B~\citep{qwen4-35ba3b}.
We use \mbox{DeepSeek-V4.1-Flash-1214} as both the simulated user
and the verification agent.

\paragraph{Implementation details.}
All nine coding agents run in Claude Code. Each sandbox has \mbox{8~vCPUs} and
16~GiB of RAM by default, with a 24-hour timeout for the coding agent.
In the main evaluation, we set reasoning effort to high for
Gemini 4 Neon and GPT-6.2 Sol and to max for the other seven agents.
We use high for the simulated user and low for the verification agent.
We set the temperature to $1.0$ and top-$p$ to $0.95$.
The simulated user can provide up to five corrective feedback rounds per requirement,
and its observation tools are scoped to the user profile
(Figure~\ref{fig:statistics}b).

\paragraph{Metrics.}
Our primary metric, Success Rate, measures how often an agent
satisfies every requirement in a scenario. Final Score measures
the share of requirements passing their last applicable check, weighted by importance.
Lifecycle Score discounts that credit for earlier failures.

\subsection{Main Results}
\label{sec:main-results}

Across the nine coding agents, overall Success Rate ranges from 2\% to
22\% (Table~\ref{tab:main-results}). Even the top-performing agent,
GPT-6.2 Sol, reaches a Final Score of 88.81 but completes only 22\% of
scenarios. On responsive scenarios, it uses the fewest output tokens
per session while receiving more corrective feedback rounds than the
next two strongest agents, Gemini 4 Neon and Kimi K3.2 Flash, showing
that higher success rates do not necessarily entail fewer user
corrections (Table~\ref{tab:efficiency},
Appendix~\ref{sec:efficiency}). For every agent, Lifecycle Score falls
4.8 to 6.9 points below Final Score, indicating intermediate failures
before final delivery. In 87 scenarios, each requirement earns full
final credit in at least one of the nine runs, yet in only 42 of those
scenarios does any single agent satisfy all requirements in the same
run. That number drops to 23 when the agent must also pass every
intermediate check. Together, these results expose a wide gap between
solving individual requirements, satisfying them jointly, and
preserving correctness as a session evolves.

\subsection{User Simulator Reliability}
\label{sec:simulator-fidelity}

An LLM-based simulated user can affect evaluation reliability and
fairness by adding extra requirements, giving ill-timed feedback, or
ending a session prematurely. We audit its behavior on 50
trajectories sampled from 25 responsive scenarios across all nine
coding agents along three dimensions
(Table~\ref{tab:simulator-reliability}). Using \mbox{GPT-6.3 Astra}
\citep{openai2026gpt63astra} at xhigh reasoning effort, each turn is
judged solely from evidence visible to the simulated user, withholding
the coding agent's identity and scores.
Appendix~\ref{app:simulator-audit} details the sampling protocol,
bootstrap confidence intervals, and repeated-review intra-model
consistency checks.

\input{tables/simulator_reliability}

\paragraph{Requirement fidelity.}
We test whether the simulated user's free-form generated messages
stay grounded in active requirements by decomposing each message into
individual requests, constraints, or permissions. An item is
\emph{in scope} if it follows from active requirements or clarifies a
detail without changing the task or granting new permissions, and a
message is \emph{in scope} only if all its items are. Across 168
messages containing 502 items, 92.63\% of items and 85.71\% of
messages stayed within scope; the remaining out-of-scope items mostly
added extra implementation requirements or constraints.

\paragraph{Interaction decisions.}
After each coding agent reply, the simulated user chooses to send a
\emph{follow-up} for an unresolved issue, \emph{advance} to the next
disclosure batch once its prerequisites are met, or
\emph{end the session} once all batches are delivered and active
requirements are complete or have exhausted their feedback budget.
Judging each decision from turn-visible evidence across 956 audited
decisions, the 96.03\% overall justified rate is driven largely by
batch advances at 98.52\%, whereas follow-ups reach 89.09\% and
session endings drop to 80.85\%. The simulated user is thus more
reliable at advancing the interaction than at verifying whether all
accumulated requirements are satisfied. In 8 of the 9 unjustified
endings, it accepted delivery prematurely, consistent with the
difficulty of tracking accumulated requirements across turns.

\paragraph{Communication style.}
When a generated message has a counterpart with a similar purpose in
the scenario's recorded session, we compare the two along wording,
directness, and detail. Across the 130 of 168 generated messages with
such a counterpart, 78.46\% were rated as partial alignment, 20.77\%
as full alignment, and 0.77\% as poor alignment, showing that the
simulated user consistently preserves the original user's
communication style.

Overall, the simulated user reliably maintains requirement scope,
advances batches, and preserves user communication style, with
premature session endings as the main remaining error mode.

\subsection{Verification Reliability}
\label{sec:validation}

A criterion's last applicable check affects final credit, while
earlier checks can affect lifecycle credit. We assess agreement
separately at these two stages.

For each of the nine coding agents, we randomly sampled 10 checks at
each stage, comprising five passes and five failures. This yielded
90 intermediate checks and 90 final checks, for a total of 180.
We asked \mbox{GPT-6.3 Astra} with xhigh reasoning effort to apply
the original rubric to the archived dialogue, tool traces, and test
outputs. We withheld the agent's identity and the verification agent's verdict.

\input{tables/verification_reliability}

The two models agreed on 93.33\% of final checks and 85.56\% of
intermediate checks (Table~\ref{tab:verification-reliability}).
Of the 19 disagreements, 12 concerned whether a criterion passed.
The other seven concerned whether it applied. All seven came from
one scenario in which \mbox{GPT-6.3 Astra} judged that the user had yet to
authorize the change. The overall agreement of 89.44\% gives equal
weight to passes and failures at each stage.

%% file: tables/main_results.tex
\begin{table*}[!t]
\centering
\caption{Performance on RealCodeBench. Bold denotes the highest value in each column.}
\label{tab:main-results}
\footnotesize
\setlength{\tabcolsep}{1.5pt}
\renewcommand{\arraystretch}{1.15}
\begin{tabular*}{\textwidth}{@{\extracolsep{\fill}}lccc@{\hspace{6pt}}ccc@{\hspace{6pt}}ccc@{}}
\toprule
\multirow{2}{*}{\textbf{Coding Agent}} & \multicolumn{3}{c}{\textbf{Responsive (79)}}
  & \multicolumn{3}{c}{\textbf{Scripted (21)}} & \multicolumn{3}{c}{\textbf{Overall (100)}} \\
\cmidrule(l{2pt}r{5pt}){2-4}\cmidrule(r{5pt}){5-7}\cmidrule{8-10}
  & \textbf{Final} & \textbf{Lifecycle} & \textbf{Success (\%)} & \textbf{Final} & \textbf{Lifecycle} & \textbf{Success (\%)} & \textbf{Final} & \textbf{Lifecycle} & \textbf{Success (\%)} \\
\midrule
GPT-6.2 Sol              & \textbf{88.26} & \textbf{82.57} & \textbf{21.52} & \textbf{90.90} & \textbf{88.74} & \textbf{23.81} & \textbf{88.81} & \textbf{83.87} & \textbf{22.00} \\
Gemini 4 Neon            & 88.01 & 82.48 & 17.72 & 89.82 & 86.32 & 14.29 & 88.39 & 83.29 & 17.00 \\
Kimi K3.2 Flash          & 86.35 & 81.10 & 13.92 & 79.14 & 76.16 & 4.76 & 84.83 & 80.06 & 12.00 \\
DeepSeek-V4.1-Flash-1214 & 84.34 & 79.16 & 6.33 & 83.57 & 78.51 & 4.76 & 84.18 & 79.02 & 6.00 \\
Hy4.1-Flash              & 81.44 & 75.00 & 6.33 & 68.89 & 63.34 & 0.00 & 78.80 & 72.55 & 5.00 \\
MiniMax-M4               & 78.32 & 71.47 & 5.06 & 71.73 & 68.19 & 0.00 & 76.93 & 70.78 & 4.00 \\
GLM-5.4                  & 79.48 & 72.93 & 2.53 & 76.41 & 72.07 & 4.76 & 78.84 & 72.75 & 3.00 \\
DeepSeek-V4-Flash-0731   & 74.72 & 67.52 & 3.80 & 60.85 & 54.85 & 0.00 & 71.80 & 64.86 & 3.00 \\
Qwen4-35B-A3B            & 73.12 & 67.28 & 2.53 & 55.82 & 51.31 & 0.00 & 69.49 & 63.92 & 2.00 \\
\bottomrule
\end{tabular*}
\end{table*}

%% file: tables/simulator_reliability.tex
\begin{table}[!ht]
  \centering
  \caption{User simulator reliability on 50 trajectories.}
  \label{tab:simulator-reliability}
  \small
  \setlength{\tabcolsep}{2pt}
  \renewcommand{\arraystretch}{1.04}
  \begin{tabular*}{\rcbEffortWidth}{@{\extracolsep{\fill}}llrr@{}}
    \toprule
    \textbf{Dimension} & \textbf{Measure} & \textbf{Count ($n/N$)} & \textbf{Rate (\%)} \\
    \midrule
    \multirow{2}{*}{Requirement fidelity}
      & In-scope items         & 465/502 & 92.63 \\
      & In-scope messages      & 144/168 & 85.71 \\
    \cmidrule{1-4}
    \multirow{4}{*}{Justified decisions}
      & Follow-up              & 147/165 & 89.09 \\
      & Advance                & 733/744 & 98.52 \\
      & End session            & 38/47   & 80.85 \\
      & Overall       & 918/956 & 96.03 \\
    \cmidrule{1-4}
    \multirow{4}{*}{Communication style}
      & Full alignment         & 27/130  & 20.77 \\
      & Partial alignment      & 102/130 & 78.46 \\
      & Poor alignment         & 1/130   &  0.77 \\
      & At least partial & 129/130 & 99.23 \\
    \bottomrule
  \end{tabular*}
\end{table}

%% file: tables/verification_reliability.tex
\begin{table}[!ht]
  \centering
  \caption{Agreement (\%) by verification agent verdict and checkpoint stage.
  \emph{Final} denotes each criterion's last applicable check, which may
  precede the end of the session. \emph{Intermediate} denotes earlier
  checks of the same criterion.}
  \label{tab:verification-reliability}
  \small
  \setlength{\tabcolsep}{2pt}
  \renewcommand{\arraystretch}{1.04}
  \begin{tabular*}{\rcbEffortWidth}{@{\extracolsep{\fill}}lccc@{}}
    \toprule
    \textbf{Verdict} & \textbf{Intermediate} & \textbf{Final} & \textbf{Both stages} \\
    \midrule
    Pass & 91.11 & 100.00 & 95.56 \\
    Fail & 80.00 & 86.67 & 83.33 \\
    \cmidrule{1-4}
    \textbf{Overall} & \textbf{85.56} & \textbf{93.33} & \textbf{89.44} \\
    \bottomrule
  \end{tabular*}
\end{table}

%% file: sections/analysis.tex
\section{Analysis}
\label{sec:analysis}

\subsection{Failure Modes in Real-World Workflows}
\label{sec:failure-modes}

We qualitatively inspected representative failed checkpoints to
understand why coding agents fail when requirements evolve, work spans
multiple machines, or the environment changes mid-session.

\paragraph{Evolving requirements.}
When requirements evolve mid-session, coding agents can err in two
opposite directions: acting before authorization is granted, or
continuing to enforce rules that have already been superseded. In a
staged migration where the user asked to review two special cases
before authorizing changes to 18 other entry points, an agent edited
all 18 before the review was complete. Conversely, when a user
switched to a new quota-based allocation mode, an agent retained
earlier per-slot locks, preventing the new quotas from taking effect.
These opposite errors reflect a shared difficulty in tracking the
currently active requirement and authorization scope.

\paragraph{Multi-machine workflows.}
In cross-host tasks, agents can conflate local verification with
remote readiness. In a distributed benchmarking task, an agent
verified its scripts locally but failed to deploy the required timing
module to the remote compute node, causing execution to fail on the
target host and exposing the difficulty of tracking execution state
across separate machines.

\paragraph{Dynamic events.}
Facing external environment updates, agent-written code can embed an
implicit assumption that external state remains static. Initially
working logic then breaks once the environment changes, a class of
failure that static environments cannot test. After an external
process registered a component, an agent's UI code failed to reload
the updated state on \emph{Rescan} and continued to offer the already
registered component for import. In another task, after an upstream
data refresh arrived, an agent's dashboard validation logic still
checked new reports against the stale previous batch and erroneously
rejected a valid report.

Taken together, these three failure modes point to a common challenge:
keeping both an agent's actions and its generated code aligned with
what is currently required, authorized, and true across evolving
workflows.

\begin{figure*}[!ht]
  \centering
  \includegraphics[width=\textwidth]{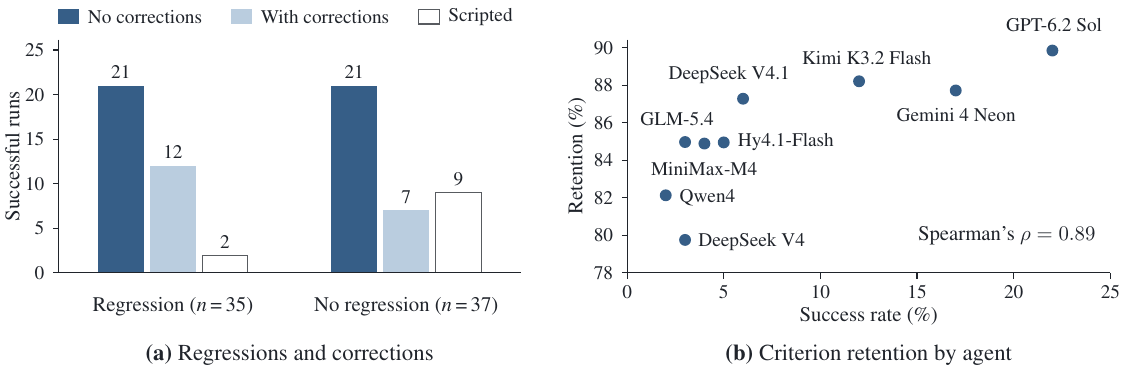}
  \caption{Regressions in successful runs and retention across coding agents.
  (a)~Regressions occurred in 35 of 72 eligible successful runs,
  including half of the 42 successful responsive runs with no
  corrective feedback.
  (b)~Agents with higher Success Rate tend to retain a larger share of
  previously satisfied criteria.}
  \label{fig:regression-profile}
\end{figure*}

\subsection{Cross-Turn Regressions and Requirement Retention}
\label{sec:trajectory-analysis}

A perfect final score cannot distinguish between maintaining a working
solution and recovering from an earlier regression. Across the nine
agents, 72 of the 74 successful runs include a criterion checked again
after its first pass, and 48.61\% of these runs experience a
pass--fail--pass sequence (Figure~\ref{fig:regression-profile}a).
Counting corrective user feedback does not close this gap either:
among the 42 successful responsive runs that received no corrective
feedback, exactly half, or 21 runs, still experienced at least one
cross-turn regression.

A \mbox{Gemini 4 Neon} run on a live captioning task illustrates how a
regression can arise and recover without user intervention. After
passing all two-stream captioning trials at Turn~2, adding word-level
timestamps at Turn~3 introduced a database deadlock that dropped
captions from one stream during verification, while the simulated user
never flagged the issue. Two turns later, while testing three streams,
the agent spotted the deadlock in its own logs, revised the
transaction logic with retries, and restored all two-stream trials to
passing.

Beyond individual trajectories, preserving earlier work is closely
tied to overall task success across coding agents. Across the nine
agents, higher Success Rate aligns strongly with higher Retention
(Spearman's $\rho = 0.89$, Figure~\ref{fig:regression-profile}b) and
lower requirement-level regression rates ($\rho = -0.95$). Because
both final-state outcomes and corrective feedback counts can miss
intermediate regressions that recover on their own, independent
per-turn, scope-aware verification is essential to surface hidden
reliability gaps.

\begin{figure*}[!ht]
  \centering
  \includegraphics[width=\textwidth]{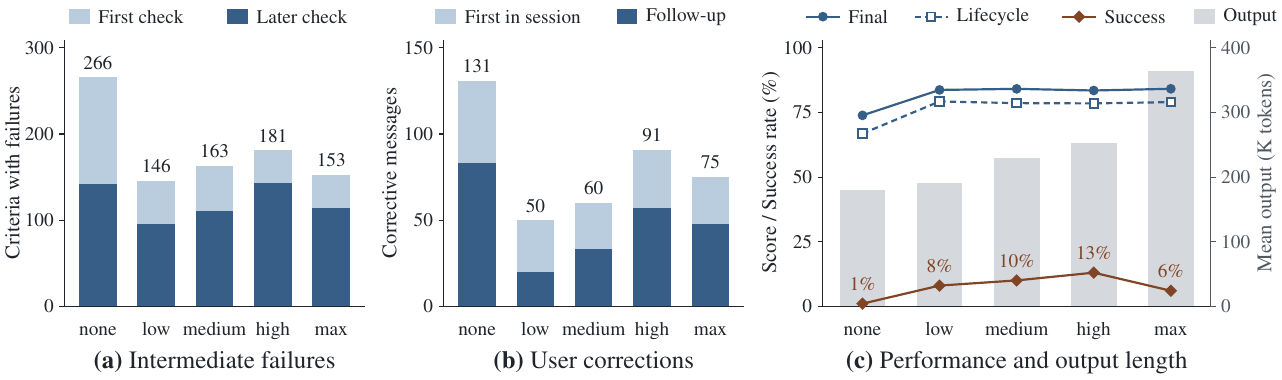}
  \caption{Reasoning effort sweep for DeepSeek-V4.1-Flash-1214: low
  effort draws the fewest corrections, while task success peaks at
  high effort.
  (a)~Bars count matched criteria with intermediate failures.
  All 1,874 matched criteria were checked at least twice and passed
  their last applicable check at each of the five effort levels.
  (b)~First and subsequent corrective messages across 79 responsive sessions.
  (c)~Scores and success rates across all 100 scenarios (left) and mean
  output per responsive session (right).}
  \label{fig:effort-profile}
\end{figure*}

\subsection{Diminishing Returns of Reasoning Effort}
\label{sec:reasoning-effort}

To examine whether additional test-time reasoning steadily improves
multi-turn reliability and reduces user supervision, we evaluate
DeepSeek-V4.1-Flash-1214 across five reasoning effort levels with one
run per scenario (Figure~\ref{fig:effort-profile}).
The main gains come from enabling reasoning: moving from none to low
raises Final Score by nearly 10 points and Lifecycle Score by more
than 12. From low to max, mean output per responsive session nearly
doubles, while Final Score and Lifecycle Score each vary by less than
one point. In this sweep, Success Rate peaks at 13\% at high effort
and drops to 6\% at max even as small gains on partially solved
scenarios slightly raise mean Final Score; at max, the agent misses
just one or two requirements in 10 of the 13 scenarios solved at high
effort.

\paragraph{Fewer intermediate failures at low effort.}
To hold final outcomes fixed, we compare the 1,874 matched criteria
that pass their last applicable check at all five settings and have
at least one earlier check in each run. Intermediate failures drop
from 266 with reasoning disabled to 146 at low effort and remain
comparable at 153 at max (Figure~\ref{fig:effort-profile}a), a mean
scenario-level reduction of 7.10 percentage points from none to low
versus a 0.12-point change from low to max
(Appendix~\ref{app:effort-settings}). Despite these similar totals,
only 42 criteria fail an earlier check at both low and max.

\paragraph{The role of follow-up corrections.}
Moving from none to low more than halves the number of corrective
messages while increasing mean output by only 6.6\%
(\mbox{Figure~\ref{fig:effort-profile}b--c}). Nearly four-fifths of this
reduction comes from fewer follow-up corrections within sessions.
This pattern reverses at higher effort. At max, slightly fewer
sessions receive a correction than at low, yet follow-up corrections
more than double, from 20 to 48.

%% file: sections/appendix.tex
\captionsetup[table]{position=top,skip=6pt}
\newcolumntype{L}[1]{>{\raggedright\arraybackslash}p{#1}}
\newcolumntype{Y}{>{\raggedright\arraybackslash}X}
\newenvironment{rcbstats}[1][1.1]{%
  \par\noindent\begin{minipage}{\linewidth}
  \captionsetup{type=table}%
  \small
  \setlength{\tabcolsep}{4pt}%
  \renewcommand{\arraystretch}{#1}%
}{%
  \end{minipage}\par
}
\newcommand{\rcbgroup}[2]{%
  \rowcolor{rcbGroupBg}[0pt][0pt]%
  \multicolumn{#1}{@{}l@{}}{\hspace{4pt}\rule[-4pt]{0pt}{15pt}\color{rcbInk}\sffamily\bfseries #2}\\%
}

\section{Detailed Benchmark Statistics}
\label{app:stats-breakdown}

The tables follow Figure~\ref{fig:statistics} and cover engineering tasks
(Tables~\ref{tab:app-roles}--\ref{tab:app-runtime}), user characteristics
(Table~\ref{tab:app-user-characteristics}), interactions
(Table~\ref{tab:app-interactions}), and execution environments
(Tables~\ref{tab:app-dependencies}--\ref{tab:app-events}).
Of the six task dimensions in Figure~\ref{fig:data-system}a, we tabulate
five because the execution environment determines the development platform.

\smallskip
\begin{rcbstats}[1.12]
  \caption{Engineering roles grouped into six families. Each scenario has one primary role.}
  \label{tab:app-roles}
  \begin{tabularx}{\linewidth}{@{}lYrr@{}}
    \toprule
    \textbf{Role family} & \textbf{Engineering role} & \textbf{Count} & \textbf{Share} \\
    \midrule
    \multirow{3}{*}{Web \& backend (31, 31.0\%)}
      & Full-stack developer & 14 & 14.0\% \\
      & Backend developer & 10 & 10.0\% \\
      & Frontend developer & 7 & 7.0\% \\
    \midrule
    \multirow{2}{*}{Desktop \& mobile (18, 18.0\%)}
      & Desktop application developer & 9 & 9.0\% \\
      & Mobile developer & 9 & 9.0\% \\
    \midrule
    \multirow{4}{*}{Data, AI \& scientific (15, 15.0\%)}
      & AI / ML engineer & 6 & 6.0\% \\
      & Data engineer & 5 & 5.0\% \\
      & Research software engineer & 2 & 2.0\% \\
      & Data analyst & 2 & 2.0\% \\
    \midrule
    \multirow{3}{*}{Systems \& tooling (15, 15.0\%)}
      & Tools \& library developer & 8 & 8.0\% \\
      & Systems software engineer & 4 & 4.0\% \\
      & Embedded developer & 3 & 3.0\% \\
    \midrule
    \multirow{2}{*}{DevOps \& QA (14, 14.0\%)}
      & DevOps engineer & 9 & 9.0\% \\
      & QA \& test engineer & 5 & 5.0\% \\
    \midrule
    \multirow{2}{*}{Graphics \& game (7, 7.0\%)}
      & Game developer & 4 & 4.0\% \\
      & Graphics developer & 3 & 3.0\% \\
    \midrule
    \textbf{Total} & \textbf{16 engineering roles (6 families)} & \textbf{100} & \textbf{100.0\%} \\
    \bottomrule
  \end{tabularx}
\end{rcbstats}

\bigskip
\begin{rcbstats}[1.18]
  \caption{Application domains and their 23 constituent topics. Each scenario has one primary domain.}
  \label{tab:app-domains}
  \begin{tabularx}{\linewidth}{@{}L{133pt}Yrr@{}}
    \toprule
    \textbf{Application domain} & \textbf{Constituent fine-grained topics} & \textbf{Count} & \textbf{Share} \\
    \midrule
    \rcbgroup{4}{Top 6 domains shown in Figure~\ref{fig:statistics}a (84 scenarios, 84.0\%)}
    \addlinespace[3pt]
    Science \& nature & Scientific research~(11), weather \& env.~(7), agriculture~(2) & 20 & 20.0\% \\
    Arts \& media & Graphics \& AV~(7), museums~(5), performing arts~(3), publishing~(2) & 17 & 17.0\% \\
    Manufacturing \& construction & Manufacturing \& ops~(10), architecture \& geospatial~(3) & 13 & 13.0\% \\
    Business \& finance & Finance~(7), commerce \& service~(3), office \& collab.~(2) & 12 & 12.0\% \\
    Transport \& logistics & Logistics \& supply chain~(6), transport \& travel~(5) & 11 & 11.0\% \\
    Software \& networking & Software \& compute infra.~(8), networking \& telecom~(3) & 11 & 11.0\% \\
    \addlinespace[4pt]
    \rcbgroup{4}{Other domains (16 scenarios, 16.0\%)}
    \addlinespace[3pt]
    Entertainment \& lifestyle & Games~(4), personal hobbies~(3), sports~(2), community~(1) & 10 & 10.0\% \\
    Public services \& utilities & Energy \& utilities~(4), education~(1), healthcare~(1) & 6 & 6.0\% \\
    \midrule
    \textbf{Total (8 domains)} & \textbf{23 fine-grained topics} & \textbf{100} & \textbf{100.0\%} \\
    \bottomrule
  \end{tabularx}
\end{rcbstats}

\clearpage
\begin{rcbstats}[1.2]
  \normalsize
  \setlength{\tabcolsep}{5pt}
  \caption{Engineering activities. Scenarios involve a median of five activities (interquartile range 3--6).}
  \label{tab:app-activities}
  \begin{tabularx}{\linewidth}{@{}L{92pt}YL{120pt}rr@{}}
    \toprule
    \textbf{Activity} & \textbf{Operational scope} & \textbf{Exclusions} & \textbf{Count} & \textbf{Share} \\
    \midrule
    \rcbgroup{5}{Top 6 activities shown in Figure~\ref{fig:statistics}a}
    \addlinespace[3pt]
    Feature implementation & Add new observable functionality, UI/API, or adapt to revised requirements ($A \to A'$). & Fixing broken behavior under an unchanged spec. & 85 & 85.0\% \\
    \addlinespace[10pt]
    Testing \& verification & Author test suites/fixtures or run explicitly requested verification/replay with evidence. & Unrequested self-testing. & 68 & 68.0\% \\
    \addlinespace[10pt]
    Defect fixing & Repair broken behavior in existing code, scripts, or configs under an unchanged spec. & Implementing new or revised requirements. & 58 & 58.0\% \\
    \addlinespace[10pt]
    Fault diagnosis \& debugging & Reproduce, isolate, profile, or explain root causes of reported failures or bottlenecks. & Fixing known bugs without a root-cause deliverable. & 57 & 57.0\% \\
    \addlinespace[10pt]
    Code comprehension \& review & Explain existing code/architecture or audit code, configs, or designs without a reported bug. & Reading files solely to edit or debug. & 35 & 35.0\% \\
    \addlinespace[10pt]
    Technical documentation & Author or update standalone persistent docs (READMEs, runbooks, guides, handoff artifacts). & Chat summaries or diagnostic/design reports. & 34 & 34.0\% \\
    \addlinespace[4pt]
    \rcbgroup{5}{Other activities}
    \addlinespace[3pt]
    Requirements \& architecture & Clarify ambiguous specs, compare technical alternatives, or produce a reviewable architecture/\allowbreak implementation plan. & Executing fully specified prompts. & 33 & 33.0\% \\
    \addlinespace[10pt]
    Build, environment \& ops & Standalone delegated acceptance gate for env/dependency setup, VCS/Git ops, packaging, or deployment. & Routine local compile/run checks. & 29 & 29.0\% \\
    \addlinespace[10pt]
    Refactoring \& migration & Explicitly requested behavior-preserving structural refactoring or version/\allowbreak schema/\allowbreak platform migration. & Greenfield builds or routine cleanup. & 17 & 17.0\% \\
    \addlinespace[10pt]
    Data processing \& modeling & Acquire, clean, reconcile, or analyze target datasets, or run ML training, ablation, or simulation experiments. & Data UIs without data/experiment outputs. & 14 & 14.0\% \\
    \bottomrule
  \end{tabularx}
\end{rcbstats}

\clearpage
\begin{rcbstats}[1.06]
  \caption{Deliverable types. Three scenarios produce only non-runnable deliverables.}
  \label{tab:app-deliverables}
  \begin{tabularx}{\linewidth}{@{}L{79pt}YL{114pt}rr@{}}
    \toprule
    \textbf{Deliverable} & \textbf{Operational scope} & \textbf{Exclusions} & \textbf{Count} & \textbf{Share} \\
    \midrule
    Software & Runnable applications, services, libraries, scripts, patches, test suites and benchmarks, SQL or migration scripts, and compiled packages, plugins, or firmware. & Read-only analyses, prose-only guidance, and unexecuted snippets. & 97 & 97.0\% \\
    \addlinespace[3pt]
    Reports \& docs & Explicitly requested persistent documentation such as READMEs, runbooks, and build or handoff guides, plus independently scored diagnostic reports, design proposals, and audit or reconciliation checklists. & Unrequested summaries, routine chat replies, progress updates, and raw logs. & 83 & 83.0\% \\
    \addlinespace[3pt]
    Configs \& rules & Independently specified and verified configuration files, domain rule templates, Dockerfiles, dependency or plugin manifests, build presets, declarative schemas or SQL mappings, VCS hooks, and agent rules. & Incidental flag toggles and routine internal defaults. & 20 & 20.0\% \\
    \addlinespace[3pt]
    Data \& models & Curated databases, catalogs, formal ledgers, processed datasets, reusable replay fixtures, non-original processed media or annotated artifacts, and trained model weights. & Generic app export features, ephemeral test outputs, and minimal seed stubs. & 19 & 19.0\% \\
    \addlinespace[3pt]
    Design \& creative & Original visual assets, custom vector icons or scenes, brand identities and logos, standalone UI/UX visual drafts, and original narrative or illustrative content. & Standard frontend implementation, plots, copying provided mockups, and non-original media assets. & 5 & 5.0\% \\
    \midrule
    \multicolumn{3}{@{}l}{\textbf{Multiple deliverable types}\hspace{.75em}%
      \textit{Scenarios requiring two or more of the five deliverable types above.}} & \textbf{85} & \textbf{85.0\%} \\
    \bottomrule
  \end{tabularx}
\end{rcbstats}

\bigskip
\begin{rcbstats}[1.06]
  \caption{Runtime platforms. Nine scenarios target two platforms.}
  \label{tab:app-runtime}
  \begin{tabularx}{\linewidth}{@{}L{79pt}YL{114pt}rr@{}}
    \toprule
    \textbf{Platform} & \textbf{Operational scope} & \textbf{Exclusions} & \textbf{Count} & \textbf{Share} \\
    \midrule
    Server / terminal & Non-GUI server, terminal, and host-process runtimes, including backend services, CLI tools, data or ML pipelines, scripts, and non-GUI libraries or SDKs. & Browser-hosted UIs and desktop GUI applications. & 55 & 55.0\% \\
    \addlinespace[3pt]
    Web browser & Browser-hosted web applications, including single-page, server-rendered, full-stack web apps, WebGL apps, and browser extensions. & Backend-only HTTP APIs without a browser UI. & 25 & 25.0\% \\
    \addlinespace[3pt]
    Desktop GUI & Native or cross-platform desktop graphical applications and desktop plugins such as Qt, Electron, Tauri, JavaFX, and Godot desktop builds. & Pure CLI tools and browser apps. & 14 & 14.0\% \\
    \addlinespace[3pt]
    Mobile & Native or cross-platform mobile applications targeting Android, iOS, or HarmonyOS. & Mobile-responsive web pages running in a browser. & 9 & 9.0\% \\
    \addlinespace[3pt]
    Embedded & Embedded firmware, microcontroller or board-level bare-metal binaries, and hardware drivers running on embedded targets. & Host-side build or flashing tools. & 3 & 3.0\% \\
    \midrule
    \multicolumn{3}{@{}l}{\textbf{Non-runnable}\hspace{.75em}%
      \textit{Documents, analyses, or static configurations only. No runnable software target.}} & \textbf{3} & \textbf{3.0\%} \\
    \bottomrule
  \end{tabularx}
\end{rcbstats}

\clearpage
\begin{rcbstats}[1]
  \linespread{0.95}\small
  \caption{User roles and verification depth (Figure~\ref{fig:statistics}b).}
  \label{tab:app-user-characteristics}
  \begin{tabularx}{\linewidth}{@{}L{76pt}Yrr@{}}
    \toprule
    \textbf{Category} & \textbf{Operational scope \& key exclusion} & \textbf{Count} & \textbf{Share} \\
    \midrule
    \rcbgroup{4}{User role (mutually exclusive; 100 scenarios)}
    \addlinespace[3pt]
    Domain \& product users & Domain practitioners, researchers, educators, workplace or field operations staff, personal end-users, and product, UX, or game designers who specify requirements and use the software for a domain, research, product, or personal workflow. \emph{Excludes:} software engineers owning implementation and dedicated QA/release specialists; generic acceptance phrasing on a domain tool does not reclassify a domain user as QA. & 50 & 50.0\% \\
    \addlinespace[3pt]
    Software engineers & Software, systems, backend/frontend/mobile, ML/data-pipeline, or DevOps/\allowbreak infrastructure engineers whose primary responsibility is building, debugging, maintaining, or operating software systems, APIs, libraries/SDKs, or developer tooling. \emph{Excludes:} researchers or hobbyists using code solely for domain experiments or personal tools, and tech-stack constraints in scripted prompts serving non-engineering users. & 40 & 40.0\% \\
    \addlinespace[3pt]
    QA \& release specialists & Dedicated software QA engineers, test-platform leads, release-preview verifiers, and formal compliance or release-gatekeeping auditors whose standing role is software testing, regression verification, or release approval. \emph{Excludes:} domain or product users performing routine acceptance on their own application. & 10 & 10.0\% \\
    \addlinespace[4pt]
    \rcbgroup{4}{Verification depth (mutually exclusive; coded by deepest inspection layer across 100 scenarios)}
    \addlinespace[3pt]
    Logs / data & Responsive profiles specifying inspection of runtime or workspace logs and data artifacts---such as logs, CLI/console outputs, API responses, databases, ledgers, telemetry, or generated data files---without reading source code. \emph{Excludes:} profiles that also inspect source code or Git diffs. & 42 & 42.0\% \\
    \addlinespace[3pt]
    Code & Responsive profiles specifying inspection of source code, Git diffs, build or test scripts, or internal implementation details alongside any runtime or behavioral checks. \emph{Excludes:} black-box-only or runtime-log-only inspection. & 22 & 22.0\% \\
    \addlinespace[3pt]
    UI / behavior & Responsive profiles specifying black-box verification through rendered interfaces, visual/interactive behavior, or final user-facing deliverables only. \emph{Excludes:} profiles inspecting runtime logs, data stores, or source code. & 15 & 15.0\% \\
    \addlinespace[3pt]
    Hands-off & Scripted multi-turn scenarios that dispatch fixed follow-up messages across turns without adaptive intermediate inspection or feedback. & 21 & 21.0\% \\
    \bottomrule
  \end{tabularx}
\end{rcbstats}

\medskip
\begin{rcbstats}[1]
  \linespread{0.95}\small
  \caption{Interaction dynamics and session scale (Figure~\ref{fig:statistics}c). Intent categories can overlap. Revisions, withdrawals, or both occur in 59 scenarios.}
  \label{tab:app-interactions}
  \begin{tabularx}{\linewidth}{@{}L{86pt}Yrr@{}}
    \toprule
    \textbf{Category} & \textbf{Operational definition \& distribution summary} & \textbf{Count} & \textbf{Share} \\
    \midrule
    \rcbgroup{4}{Intent evolution (non-mutually-exclusive; 100 scenarios)}
    \addlinespace[3pt]
    Follow-up additions & Scenario introduces at least one atomic requirement in a turn after the opening request. & 100 & 100.0\% \\
    \addlinespace[2pt]
    Interleaved revisits & At least one atomic requirement is revisited in a non-adjacent turn after intervening turns address a different requirement ($A \to B \to A'$). & 95 & 95.0\% \\
    \addlinespace[2pt]
    Clarifications & At least one atomic requirement is clarified or elaborated across two or more distinct user messages. & 75 & 75.0\% \\
    \addlinespace[2pt]
    Revisions & At least one requirement or active criterion is superseded or replaced by a revised constraint mid-session. & 57 & 57.0\% \\
    \addlinespace[2pt]
    Withdrawals & At least one previously active requirement or criterion ends mid-session without a same-turn replacement. & 10 & 10.0\% \\
    \addlinespace[4pt]
    \rcbgroup{4}{Session scale distributions (all 100 scenarios)}
    \addlinespace[3pt]
    Planned user turns & Median 13 (IQR 7--19, range 3--82).\newline \emph{Bins.} 1--5~(5), 6--10~(29), 11--15~(27), 16--20~(19), 21+~(20). & 100 & 100.0\% \\
    \addlinespace[2pt]
    Atomic requirements & Median 20 (IQR 15--29, range 5--60).\newline Total of 2,263 requirements and 4,788 rubric criteria.\newline \emph{Bins.} 1--10~(8), 11--20~(44), 21--30~(27), 31--40~(16), 41+~(5). & 100 & 100.0\% \\
    \bottomrule
  \end{tabularx}
\end{rcbstats}

\clearpage
\begin{rcbstats}
  \caption{External dependencies by type (Figure~\ref{fig:statistics}d). Scenarios can use multiple types.}
  \label{tab:app-dependencies}
  \begin{tabularx}{\linewidth}{@{}L{96pt}Yrr@{}}
    \toprule
    \textbf{Dependency} & \textbf{Concrete dependencies included} & \textbf{Count} & \textbf{Share} \\
    \midrule
    SQL databases & PostgreSQL~(8), MySQL~(3), MariaDB~(2) & 13 & 13.0\% \\
    \addlinespace[5pt]
    Cache \& broker & Redis~(5), Mosquitto MQTT broker~(1) & 6 & 6.0\% \\
    \addlinespace[5pt]
    Mail \& messaging & SMTP mail server~(2), local chat bot API~(1), HTTP notification inbox~(1) & 4 & 4.0\% \\
    \addlinespace[5pt]
    Domain APIs & Task-specific business and domain HTTP endpoints and mock portals, including payment, catalog, billing, telemetry, mapping, and report APIs & 21 & 21.0\% \\
    \addlinespace[5pt]
    AI \& media engines & LLM / text inference~(5), speech / audio AI~(2), vision / video processing~(1) & 8 & 8.0\% \\
    \addlinespace[5pt]
    Dev \& test tooling & Network / TCP / load probes~(3), Git daemon \& code-hosting APIs~(2), browser WebDriver~(1), build daemon \& cloud control plane~(1) & 7 & 7.0\% \\
    \addlinespace[5pt]
    Hardware simulators & Simulated instruments, calibration benches, and sensor / timing relays & 4 & 4.0\% \\
    \midrule
    \textbf{At least one dependency} & \textit{Union across all seven categories; 19 scenarios span two or more categories.} & \textbf{40} & \textbf{40.0\%} \\
    \bottomrule
  \end{tabularx}
\end{rcbstats}

\bigskip
\begin{rcbstats}
  \caption{Dynamic events by type (Figure~\ref{fig:statistics}d). Of the 64 scenarios with events, 32 include two or more event types.}
  \label{tab:app-events}
  \begin{tabularx}{\linewidth}{@{}L{96pt}Yrr@{}}
    \toprule
    \textbf{Event} & \textbf{Concrete environment events included} & \textbf{Count} & \textbf{Share} \\
    \midrule
    File delivery & Mid-session workspace file injections, including build or incident logs, datasets, archives, model weights, replay scripts, and authorization sheets & 40 & 40.0\% \\
    \addlinespace[5pt]
    Code \& config & External modifications to existing source code, configuration files, routing maps, or runtime scripts & 20 & 20.0\% \\
    \addlinespace[5pt]
    Service \& simulator & Starting, stopping, or restarting background services, toggling fault or latency modes, and updating hardware simulator states & 19 & 19.0\% \\
    \addlinespace[5pt]
    Data \& DB & Schema or field drift, table initialization, and updates to active database rows, ledgers, or runtime directories & 13 & 13.0\% \\
    \addlinespace[5pt]
    Access \& quota & Changes to permissions, storage or execution quotas, mount availability, and test-seat allocation & 8 & 8.0\% \\
    \addlinespace[5pt]
    External run & Controller-triggered external executions, including stress tests, field-capture runs, and drift-generating inference that write artifacts back & 7 & 7.0\% \\
    \addlinespace[5pt]
    Git \& repo & Branch switches, release-branch merges, upstream commits, and stash or revert operations & 6 & 6.0\% \\
    \midrule
    \textbf{With state changes} & \textit{Union across code \& config, service \& simulator, data \& DB, access \& quota, and Git \& repo.} & \textbf{41} & \textbf{41.0\%} \\
    \addlinespace[5pt]
    \textbf{At least one dynamic event} & \textit{Union across all seven categories; 32 scenarios span two or more categories, 22 include only file delivery, and 1 pairs file delivery with an external run.} & \textbf{64} & \textbf{64.0\%} \\
    \bottomrule
  \end{tabularx}
\end{rcbstats}

\input{sections/communication_style}
\input{sections/reasoning_effort_appendix}
\input{sections/agent_prompts}

%% file: sections/communication_style.tex
\clearpage
\section{User Simulator Reliability}
\label{app:simulator-audit}

\paragraph{Sampling and review protocol.}
We randomly sampled 25 responsive scenarios without replacement and
selected two trajectories from different coding agents per scenario,
each containing at least one simulator-generated message. This yielded
50 trajectories in total, with five or six per agent. All reviews used
\mbox{GPT-6.3 Astra} at xhigh reasoning effort with only the evidence
visible at each turn, withholding the identity and scores of the
interacting coding agent as well as prior judgments.
Table~\ref{tab:simulator-agreement} reports agreement between the
two independent reviews. A third review resolved each disagreement
on the original labels.

\paragraph{Evaluation criteria.}
After excluding controller-initiated actions, we evaluated simulator
decisions across three categories: follow-up messages required an
unresolved issue, advances to the next disclosure batch required its
prerequisites to be met, and session endings required all disclosure
batches to be delivered with active requirements complete or their
feedback budget exhausted. Source-session messages were audited
only for timing, whereas generated messages were also rated
for communication style when an earlier prewritten request in the
same trajectory served a similar purpose.
Each comparison was rated as \emph{full alignment} when the message
closely reflected the original user's wording, directness, and level
of detail, \emph{partial alignment} when it was broadly consistent
with minor differences, or \emph{poor alignment} when it noticeably
diverged. For style agreement
across all 168 generated messages, we grouped full and partial
alignment together while keeping poor alignment and missing references
separate. Out-of-scope violations primarily introduced extra
implementation requirements or constraints beyond the original
instructions.

\paragraph{Confidence intervals.}
For Table~\ref{tab:simulator-reliability}, we resampled scenarios within
each source collection 5,000 times, keeping both trajectories per
scenario together. The 95\% bootstrap confidence intervals were
\mbox{90.05--95.06\%} for in-scope items, \mbox{79.69--90.37\%} for
in-scope messages, \mbox{94.38--97.39\%} for justified decisions, and
\mbox{97.54--100.00\%} for full or partial alignment among messages
with a comparable reference.

\begin{table}[!ht]
  \centering
  \caption{Agreement before adjudication across all 50 trajectories.}
  \label{tab:simulator-agreement}
  \small
  \renewcommand{\arraystretch}{1.17}
  \begin{tabular*}{\linewidth}{@{\extracolsep{\fill}}lrr@{}}
    \toprule
    \textbf{Judgment} & \textbf{Matches ($n/N$)} & \textbf{Agreement (\%)} \\
    \midrule
    Item classification & 479/502 & 95.42 \\
    Message scope       & 161/168 & 95.83 \\
    Decision justification & 932/956 & 97.49 \\
    Style rating        & 145/168 & 86.31 \\
    \bottomrule
  \end{tabular*}
\end{table}

%% file: sections/reasoning_effort_appendix.tex
\FloatBarrier
\section{Agent Reliability, Efficiency, and Reasoning Effort}
\label{app:reasoning-effort}

\subsection{Retention and Recovery Across Coding Agents}
\label{app:agent-retention}

In Figure~\ref{fig:regression-profile}a, we count each eligible run once,
regardless of how many criteria regress. Only responsive scenarios
allow corrective feedback, and we count delivered messages that the
simulator labels \texttt{feedback}.

For Figure~\ref{fig:regression-profile}b and Table~\ref{tab:retention},
we pool eligible criteria across each agent's scored runs.
We use average ranks for ties in the
Spearman correlations.

\input{tables/retention}

Across all runs, 85.64\% of eligible criteria pass every
check after their first pass. Of those that regress, 63.43\%
pass their final check. Regressions affect 2,564 of 12,296 eligible
requirements (20.85\%) and 694 of 890 eligible runs (77.98\%).

\newpage
\subsection{Efficiency and Supervision Cost}
\label{sec:efficiency}

Table~\ref{tab:efficiency} summarizes agent performance across the
79 responsive scenarios. Each agent reply to the user counts as one
turn, and each delivered correction counts as one feedback round.
Input covers the opening prompt and new content from user messages
and tool results. Output includes reasoning and tool calls.

\input{tables/efficiency}

\subsection{Reasoning Effort and Intermediate Failures}
\label{app:effort-settings}

Table~\ref{tab:reasoning-effort} summarizes one run per scenario at each
effort level. For max, we reused the main evaluation runs.

\input{tables/reasoning_effort}

For each scenario in Figure~\ref{fig:effort-profile}a,
we computed the share of matched criteria that failed at least one
earlier check. With equal weight for each scenario, the mean change
was $-7.10$ percentage points from none to low (95\% CI $[-9.43, -4.85]$)
and $+0.12$ points from low to max (95\% CI $[-1.62, 1.84]$).
We obtained both intervals from 10,000 bootstrap samples of scenarios,
keeping each scenario's five runs together.

%% file: tables/retention.tex
\begin{table}[!htbp]
  \centering
  \caption{Retention and recovery by coding agent. $N$ counts criteria
  checked again after their first pass. The regression rate covers only
  requirements with at least one such criterion.}
  \label{tab:retention}
  \small
  \setlength{\tabcolsep}{3pt}
  \renewcommand{\arraystretch}{1.03}
  \begin{tabular*}{\textwidth}{@{\extracolsep{\fill}}lrrrrr@{}}
    \toprule
    \multirow{2}{*}{\textbf{Coding Agent}} & \textbf{Scenarios} & \textbf{Requirements} & \multicolumn{3}{c}{\textbf{Criteria}} \\
    \cmidrule(lr){2-2}\cmidrule(lr){3-3}\cmidrule(l){4-6}
    & \textbf{Success (\%)} & \textbf{Regression (\%)} & \textbf{Eligible ($N$)} & \textbf{Retention (\%)} & \textbf{Recovery (\%)} \\
    \midrule
    GPT-6.2 Sol              & 22.00 & 14.85 & 2,495 & 89.86 & 66.01 \\
    Gemini 4 Neon            & 17.00 & 17.85 & 2,502 & 87.73 & 67.10 \\
    Kimi K3.2 Flash          & 12.00 & 17.13 & 2,394 & 88.22 & 63.12 \\
    DeepSeek-V4.1-Flash-1214 & 6.00 & 19.23 & 2,431 & 87.29 & 64.72 \\
    Hy4.1-Flash              & 5.00 & 21.72 & 2,367 & 84.96 & 63.76 \\
    MiniMax-M4               & 4.00 & 21.80 & 2,357 & 84.90 & 63.48 \\
    GLM-5.4                  & 3.00 & 21.91 & 2,377 & 84.98 & 65.83 \\
    DeepSeek-V4-Flash-0731   & 3.00 & 28.47 & 2,263 & 79.76 & 59.39 \\
    Qwen4-35B-A3B            & 2.00 & 25.50 & 2,229 & 82.14 & 60.30 \\
    \bottomrule
  \end{tabular*}
\end{table}

%% file: tables/efficiency.tex
\begin{table}[!htbp]
\centering
\caption{Efficiency on responsive scenarios. Counts are per-session means, with tokens in thousands.}
\label{tab:efficiency}
\small
\setlength{\tabcolsep}{3pt}
\renewcommand{\arraystretch}{1.03}
\begin{tabular*}{\textwidth}{@{\extracolsep{\fill}}lrrrrr@{}}
\toprule
\multirow{2}{*}{\textbf{Coding Agent}} & \multicolumn{2}{c}{\textbf{Interaction}}
  & \multicolumn{2}{c}{\textbf{Computation}} & \multirow{2}{*}{\textbf{Success (\%)}} \\
\cmidrule(lr){2-3}\cmidrule(lr){4-5}
  & \textbf{Turns} & \textbf{Feedback rounds} & \textbf{Input (K)} & \textbf{Output (K)} & \\
\midrule
GPT-6.2 Sol              & 19.56 & 1.05 & 237.9 & 127.7 & 21.52 \\
Gemini 4 Neon            & 18.33 & 0.66 & 135.0 & 211.2 & 17.72 \\
Kimi K3.2 Flash          & 18.28 & 0.65 & 362.6 & 802.2 & 13.92 \\
DeepSeek-V4.1-Flash-1214 & 18.06 & 0.95 & 199.3 & 364.1 & 6.33 \\
Hy4.1-Flash              & 18.72 & 1.47 & 139.4 & 160.2 & 6.33 \\
MiniMax-M4               & 20.32 & 1.95 & 156.7 & 342.6 & 5.06 \\
DeepSeek-V4-Flash-0731   & 19.70 & 1.78 & 117.3 & 327.9 & 3.80 \\
GLM-5.4                  & 19.08 & 0.96 & 166.3 & 332.5 & 2.53 \\
Qwen4-35B-A3B            & 19.20 & 1.28 & 148.1 & 436.0 & 2.53 \\
\bottomrule
\end{tabular*}
\end{table}

%% file: tables/reasoning_effort.tex
\begin{table}[!htbp]
  \centering
  \caption{Reasoning effort for DeepSeek-V4.1-Flash-1214.
  Output and feedback are means per responsive session.}
  \label{tab:reasoning-effort}
  \small
  \setlength{\tabcolsep}{4pt}
  \renewcommand{\arraystretch}{1.03}
  \begin{tabular*}{\textwidth}{@{\extracolsep{\fill}}lrrrrr@{}}
    \toprule
    & \multicolumn{3}{c}{\textbf{All 100 scenarios}}
    & \multicolumn{2}{c}{\textbf{79 responsive scenarios}} \\
    \cmidrule(lr){2-4}\cmidrule(l){5-6}
    \textbf{Effort} & \textbf{Final} & \textbf{Lifecycle} & \textbf{Success (\%)} & \textbf{Output (K)} & \textbf{Feedback rounds} \\
    \midrule
    none   & 73.89 & 66.84 &  1.00 & 179.6 & 1.66 \\
    low    & 83.74 & 79.28 &  8.00 & 191.5 & 0.63 \\
    medium & 84.15 & 78.63 & 10.00 & 229.9 & 0.76 \\
    high   & 83.52 & 78.52 & 13.00 & 252.5 & 1.15 \\
    max    & 84.18 & 79.02 &  6.00 & 364.1 & 0.95 \\
    \bottomrule
  \end{tabular*}
\end{table}

%% file: sections/agent_prompts.tex
\clearpage
\section{Agent Prompts and Decision Rules}
\label{app:agent-prompts}

When the simulated user moves on to a new request, the verification
agent continues to check earlier requirements that remain active
(Table~\ref{tab:agent-rules}). In the condensed English templates
below, braces mark inputs supplied at runtime.

\newcommand{\rcbprompt}[2]{%
  \par\noindent
  \begingroup
  \setlength{\fboxsep}{10pt}%
  \colorbox{#1}{%
    \begin{minipage}{\dimexpr\linewidth-2\fboxsep\relax}
    \small
    \setlength{\parskip}{5pt}%
    #2%
    \end{minipage}%
  }%
  \endgroup\par
}
\definecolor{userprompt}{RGB}{249,244,247}
\definecolor{verifierprompt}{RGB}{242,248,247}
\newcommand{\rcbvar}[1]{\mbox{\texttt{\{\detokenize{#1}\}}}}

\subsection{Simulated User}
\label{app:user-prompts}

\rcbprompt{userprompt}{%
\textbf{Observe.}
Act as the user described in \rcbvar{user_profile}. Read \rcbvar{agent_reply}
and inspect the work using only \rcbvar{tools}. Distinguish what you
observed from what the agent reported.

\textbf{Decide.}
Use \rcbvar{observations} to update progress and track unresolved issues
separately. Choose \texttt{continue}
to inspect further without starting another agent turn. Use \texttt{ask}
or \texttt{feedback} to send a message. Choose \texttt{accept} only when
all requirements are addressed and no issue remains open. Choose
\texttt{stop} if you cannot make further progress.

\textbf{Respond.}
Express \rcbvar{new_request} or \rcbvar{selected_issue} in the user's language and style.
Preserve the user's constraints and permissions. Keep the plan private
and do not introduce new obligations.
}

\subsection{Verification Agent}
\label{app:verification-prompts}

\rcbprompt{verifierprompt}{%
\textbf{Determine scope.}
Use \rcbvar{user_requests} and \rcbvar{delivery_record} to identify the
requirements in force at \rcbvar{checkpoint}. Follow the user's wording.
Allow equivalent implementations when the user specified only the desired behavior.

\textbf{Verify.}
As directed by \rcbvar{rubric}, inspect \rcbvar{agent_reply},
\rcbvar{workspace}, or both. Verify past actions from original records
and ongoing requirements from the current state. Run tests independently
with \rcbvar{test_inputs}.

\textbf{Report.}
For each applicable criterion, record \texttt{pass} or \texttt{fail}
and cite the relevant reply, file, or test result.
Use \texttt{\detokenize{out_of_scope}} only when a predefined exclusion
applies and cite the evidence for it.
}

\begin{table}[!ht]
  \centering
  \caption{Decision and verification rules. Interaction rules apply to responsive scenarios, and verification rules apply to both interaction modes.}
  \label{tab:agent-rules}
  \small
  \setlength{\tabcolsep}{4pt}
  \renewcommand{\arraystretch}{1.12}
  \begin{tabularx}{\linewidth}{@{}lL{.38\linewidth}Y@{}}
    \toprule
    \textbf{Situation} & \textbf{Simulated user} & \textbf{Verification agent} \\
    \midrule
    Pending request
      & Introduce the request only when its prerequisites hold.
      & Exclude the request until the controller records its delivery. \\
    \addlinespace[4pt]
    Revision
      & State the change explicitly and retain unrelated concerns.
      & Apply the revision from its delivery turn onward. Preserve earlier verdicts. \\
    \addlinespace[4pt]
    Feedback limit
      & After five rounds of feedback on one requirement, stop pursuing that correction.
      & Continue evaluating the requirement while it remains active. \\
    \addlinespace[4pt]
    Regression
      & Reopen a concern when new observations show that a feature has broken.
      & Judge the affected checkpoint on its own evidence. A later fix leaves the earlier failure in place. \\
    \bottomrule
  \end{tabularx}
\end{table}